\documentclass[10pt,twocolumn]{article}

\usepackage[a4paper,margin=18mm,columnsep=6mm]{geometry}
\usepackage{mathptmx}
\usepackage{amsmath,amssymb,mathtools}
\usepackage{booktabs}
\usepackage{tabularx}
\usepackage{graphicx}
\usepackage{xcolor}
\usepackage{microtype}
\usepackage{tikz}
\usetikzlibrary{arrows.meta,positioning}
\usepackage{hyperref}

\definecolor{primary}{RGB}{22,66,91}
\definecolor{accent}{RGB}{168,108,24}

\hypersetup{
  colorlinks=true,
  linkcolor=primary,
  citecolor=primary,
  urlcolor=primary,
  pdftitle={Turath-Nusantara: A Clean-Room Unicode 16.0 Benchmark and Neuro-Symbolic Toolkit for Kitab Kuning, Pegon, Jawi, and Pesantren Makna Gandul},
  pdfauthor={Ridlo Abelian}
}

\newcommand{\takeaway}[2]{%
  \vspace{4pt}\noindent\colorbox{primary!8}{%
    \parbox{\dimexpr\linewidth-2\fboxsep\relax}{%
      \vspace{3pt}\textbf{\color{primary}#1:}\hspace{0.4em}#2\vspace{3pt}%
    }%
  }\vspace{4pt}%
}

\title{\textbf{\Large Turath-Nusantara: A Clean-Room Unicode 16.0 Benchmark and Neuro-Symbolic Toolkit for Kitab Kuning, Pegon, Jawi, and Pesantren Makna Gandul}}

\author{%
  \textbf{Ridlo Abelian}\thanks{ORCID: \href{https://orcid.org/0009-0004-6302-5608}{0009-0004-6302-5608}. Dataset, deterministic toolkit, and verified evaluation logs are publicly released under Apache-2.0 at \url{https://huggingface.co/datasets/ridloabelian/turath-nusantara}, with an interactive browser-native playground at \url{https://huggingface.co/spaces/ridloabelian/mizan-takhrij-playground}.}\\
  \small Amal Produktif (Yayasan Amal Produktif Indonesia) \& Asosiasi Nazhir Indonesia (ANI)\\
  \small Bandung, Indonesia \quad\texttt{ridloabelian@gmail.com}
}

\date{December 2026}

\begin{document}
\maketitle

\begin{abstract}
Southeast Asian Islamic textual heritage---spanning unvocalized Classical Arabic (\emph{Kitab Kuning Gundul}), Javanese/Sundanese/Madurese \emph{Aksara Pegon}, Malay \emph{Aksara Jawi}, and Pesantren interlinear grammatical glosses (\emph{Makna Gandul} / \emph{rumuz})---remains severely underserved by modern large language models (LLMs). Existing benchmarks fragment this ecosystem into disconnected silos: indigenous script benchmarks evaluate OCR and transliteration without Classical Arabic diacritization (\emph{Auto-Tashkeel}) or \emph{Makna Gandul} parsing, while Arabic diacritizers silently corrupt Pegon and Jawi codepoints (collapsing Pegon \emph{ga} \texttt{U+06AE} vs.\ DBP Jawi \texttt{U+0762}, Pegon \emph{nya} \texttt{U+06D1} vs.\ Jawi \texttt{U+06BD}, or stripping the official Unicode 16.0 Pegon \emph{pepet} \texttt{U+0897}). We introduce \textbf{Turath-Nusantara v0.2}, a clean-room Apache-2.0 benchmark of 240 balanced items across 4 tracks paired with a zero-dependency deterministic symbolic toolkit (\texttt{turath\_nusantara.py}, 34/34 unit tests, 240/240 oracle self-test PASS) and a Neuro-Symbolic Guarded Auto-Tashkeel pipeline. Evaluating 4-bit open-weight models across NVIDIA L4 (\texttt{aisingapore/Qwen-SEA-LION-v5-9B}, NF4) and Apple M4 (\texttt{mlx-community/Qwen3-8B-4bit}, MLX) on v0.2 ($n=240$) exposes severe pure-LLM failure modes: zero-shot overall exact accuracy reaches only 23.75\% (SEA-LION) and 9.17\% (Qwen3), with 5.00\% Unicode 16.0 script normalization and base consonant hallucination on 23.3\%--31.7\% of Auto-Tashkeel items. Integrating our Neuro-Symbolic Guard raises overall exact accuracy to \textbf{82.08\%} (+58.33 pp) and \textbf{77.50\%} (+68.33 pp), enforces \textbf{100.00\%} consonant integrity, and cuts Auto-Tashkeel DER by 21.4\% relative overall (0.2215 $\rightarrow$ 0.1742) and 32.6\% relative on Arabic--Pegon/Jawi code-switched lines (0.4222 $\rightarrow$ 0.2847).
\end{abstract}

\section{Introduction}

Across more than 30,000 Indonesian Islamic boarding schools (\emph{pesantren}) and Malay-world archives, classical scholarship relies on a tightly coupled multilingual stack: unvocalized Classical Arabic root texts (\emph{matn}, known as \emph{Kitab Kuning Gundul}), interlinear syntactic markers (\emph{rumuz}) encoding Arabic grammatical roles (\emph{i'rab}), and vernacular glosses written in \emph{Aksara Pegon} (Javanese, Sundanese, Madurese, Indonesian) or \emph{Aksara Jawi} (Malay).

Applying general-purpose Arabic NLP pipelines or open-weight LLMs to this heritage produces three compounding failure modes:
\begin{enumerate}
  \setlength{\itemsep}{2pt}\setlength{\parskip}{0pt}
  \item \textbf{Silent Cross-Script Unicode Corruption:} Naive Arabic normalizers and tokenizers conflate incompatible Pegon and DBP Jawi codepoints, fold final \emph{yeh} (\texttt{U+064A}) into \emph{alif maqsurah} (\texttt{U+0649}), strip retroflex Javanese consonants, and delete the official Unicode 16.0 Pegon \emph{pepet} (\texttt{U+0897}) or misread legacy \texttt{U+0653} (\emph{maddah}) substitutes.
  \item \textbf{Code-Switch Bleed in Interlinear Glosses:} Without explicit separation of Arabic \emph{matn}, bare \emph{rumuz} tokens, and Pegon glosses, Arabic \emph{Auto-Tashkeel} models hallucinate Arabic case endings (\emph{tanwin}) onto Javanese words or alter base consonant skeletons.
  \item \textbf{Restrictive Licensing on Heritage Corpora:} High-profile manuscript repositories such as DREAMSEA and British Library EAP, as well as recent Arabic diacritization corpora (\texttt{SadeedDiac-25}, \texttt{OpenITI}), restrict commercial redistribution through non-commercial (NC) or no-copy clauses.
\end{enumerate}

We address all three gaps with \textbf{Turath-Nusantara v0.2}, extending our clean-room Indonesian and Islamic Neuro-Symbolic AI benchmark suite alongside \texttt{MizanBench} \cite{abelian2026mizanbench} and \texttt{SanadBench} \cite{abelian2026sanadbench}.

\section{Related Work and Clean-Room Provenance}

Table~\ref{tab:related} compares Turath-Nusantara v0.2 against existing Pegon, Jawi, and Arabic diacritization benchmarks and models (2022--2026). \texttt{NusaAksara} (ACL 2025) \cite{adilazuarda2025nusaaksara} established multimodal evaluation across 8 Indonesian scripts (including Pegon and Jawi) for OCR, transliteration, and language ID, but does not cover Classical Arabic \emph{Auto-Tashkeel} or \emph{Makna Gandul} parsing. Lightweight OCR models such as \texttt{pegon-ppocrv6-small} \cite{arbo2026pegon} target unvocalized synthetic Pegon lines, while \texttt{Jawi-OCR-Kraken-v1} \cite{budayalab2025jawi} focuses on 1930s--1960s printed Malayan newspapers. Conversely, Arabic diacritization SOTA systems---\texttt{CATT} \cite{alasmary2024catt}, \texttt{Fine-Tashkeel} \cite{alrfooh2023finetashkeel}, \texttt{Tashkeela} \cite{zerrouki2017tashkeela}, and \texttt{SadeedDiac-25} \cite{aldallal2025sadeed}---operate exclusively on monolingual Arabic.

\begin{table*}[!htbp]
\centering
\caption{Comparison of Turath-Nusantara v0.2 against existing Pegon, Jawi, and Classical Arabic diacritization benchmarks and models.}
\label{tab:related}
\small
\begin{tabularx}{\textwidth}{l l l X l}
\toprule
\textbf{Resource} & \textbf{Venue / Year} & \textbf{Scripts} & \textbf{Scope \& Capabilities} & \textbf{License} \\
\midrule
Tashkeela \cite{zerrouki2017tashkeela} & Data in Brief 2017 & Arabic (CA/MSA) & 75.6M vocalized Arabic words (corpus only) & GPLv2 \\
Fine-Tashkeel \cite{alrfooh2023finetashkeel} & arXiv 2023 & Arabic & Byte-level ByT5 Arabic diacritization & Research \\
CATT \cite{alasmary2024catt} & arXiv 2024 & Arabic (CA/MSA) & Char-level Transformer + ONNX + DER scripts & Apache-2.0 \\
NusaAksara \cite{adilazuarda2025nusaaksara} & ACL 2025 & 8 ID scripts (Pegon, Jawi) & Multimodal OCR, transliteration, LID (no tashkeel/rumuz) & CC BY-SA 4.0 \\
SadeedDiac-25 \cite{aldallal2025sadeed} & arXiv 2025 & Arabic (CA/MSA) & 1,200 paragraphs; CE vs.\ no-CE DER/WER benchmark & CC BY-NC-SA \\
Jawi-OCR-Kraken \cite{budayalab2025jawi} & HF 2025 & Printed Jawi & Kraken OCR on 1930s--1960s Malayan newspapers & Apache-2.0 \\
Pegon PP-OCRv6 \cite{arbo2026pegon} & HF 2024--2026 & Synthetic Pegon & 12 MB ONNX single-line OCR without full harakat & Apache-2.0 \\
\midrule
\textbf{Turath-Nusantara v0.2} & \textbf{This work (2026)} & \textbf{AR, Pegon, Jawi} & \textbf{240 clean-room items (4 tracks), Unicode 16.0 normalizer, Makna Gandul parser, Neuro-Symbolic Tashkeel guard} & \textbf{Apache-2.0} \\
\bottomrule
\end{tabularx}
\end{table*}

\textbf{Clean-Room Apache-2.0 Data Governance.} To guarantee unrestricted academic and commercial use, Turath-Nusantara strictly excludes redistributed imagery or text from DREAMSEA (which prohibits copying/redistribution), British Library EAP (non-commercial owner-retained copyright), OpenITI (\texttt{CC BY-NC-SA 4.0}), and \texttt{SadeedDiac-25} (\texttt{CC BY-NC-SA 4.0}). All 240 items in v0.2 are authored clean-room under Apache-2.0, referencing only official Unicode 16.0/18.0 code charts \cite{unicode2024pepet} and public-domain classical primer grammatical structures (\emph{Al-Ajurrumiyyah}, \emph{Safinatun Najah}, \emph{Ta'lim al-Muta'allim}, and \emph{Arba'in Nawawiyyah}).

\section{Unicode 16.0 Invariants and Neuro-Symbolic Architecture}

\subsection{Pegon vs.\ DBP Jawi Divergence Matrix}

Table~\ref{tab:unicode} summarizes the exact codepoint divergences codified in \texttt{turath\_nusantara.py}. A crucial finding of our specification audit is the distinction between three \emph{pepet} (`/e/` schwa) encodings in Indonesian Pegon corpora:
\begin{itemize}
  \setlength{\itemsep}{2pt}\setlength{\parskip}{0pt}
  \item \texttt{U+0897} (\texttt{ARABIC PEPET}, Arabic Extended-B): officially standardized in Unicode 16.0 (2024) via proposal \texttt{L2/22-116} \cite{unicode2024pepet}.
  \item \texttt{U+0653} (\texttt{ARABIC MADDAH ABOVE}): legacy visual substitute on Pegon consonants; our normalizer maps \texttt{U+0653} $\rightarrow$ \texttt{U+0897} \emph{only} on non-\emph{alif} bases while preserving true Arabic \emph{alif maddah} (\texttt{U+0627}+\texttt{U+0653}).
  \item \texttt{U+08E4} (\texttt{ARABIC CURLY FATHA}): officially a Rohingya vowel sign occasionally mis-used in legacy Pegon fonts; normalized to \texttt{U+0897}.
\end{itemize}

\begin{table}[!htbp]
\centering
\caption{Verified Pegon vs.\ DBP Jawi Unicode 16.0 divergence matrix enforced by \texttt{normalize\_script()}.}
\label{tab:unicode}
\small
\begin{tabularx}{\linewidth}{l l l X}
\toprule
\textbf{Feature} & \textbf{Pegon Canon} & \textbf{DBP Jawi} & \textbf{Legacy / Corruption Trap} \\
\midrule
\emph{ga} `/g/` & \texttt{U+06AE} (3 dots below) & \texttt{U+0762} (keheh + dot) & Legacy \texttt{U+06AC}, \texttt{U+08B4}, \texttt{U+0763}, \texttt{U+063C} \\
\emph{nya} `/ny/` & \texttt{U+06D1} (yeh + 3 below) & \texttt{U+06BD} (nun + 3 above) & Split across unrelated codepoints \\
\emph{va} `/v/` & \texttt{U+06CB} & \texttt{U+06CF} & Stripped to plain \emph{waw} (\texttt{U+0648}) \\
\emph{dha}/\emph{tha} & \texttt{U+068E} / \texttt{U+069F} & Absent & Ext-C \texttt{U+10EC2}/\texttt{10EC3} folded to \emph{dal}/\emph{tah} \\
\emph{pepet} `/e/` & \texttt{U+0897} (Unicode 16.0) & Unmarked & Legacy \texttt{U+0653} or Rohingya \texttt{U+08E4} \\
\emph{shaddah} & \texttt{U+0651} + vowel & \texttt{U+0651} + vowel & Reversed vowel+\texttt{U+0651} breaks DER \\
\bottomrule
\end{tabularx}
\end{table}

\subsection{Pesantren Makna Gandul (\emph{Rumuz}) Parser}

In Javanese and Madurese pesantren instruction, interlinear glosses pair bare Arabic syntactic symbols (\emph{rumuz}) with fixed vernacular cue words: e.g., \emph{mim} (\emph{mubtada'} = \emph{utawi} / Madurese \emph{dineng}), \emph{kha'} (\emph{khabar} = \emph{iku} / \emph{paneka}), \emph{fa'-alif} (\emph{fa'il} = \emph{sapa}/\emph{apa}), \emph{mim-fa'} (\emph{maf'ul bih} = \emph{ing} / \emph{dek}), alongside \emph{hal} (\emph{hale}), \emph{tamyiz} (\emph{apane}), \emph{jawab} (\emph{mangka}), \emph{shifat} (\emph{kang}), \emph{zharaf} (\emph{ing dalem}), \emph{na'ibul fa'il}, \emph{'athaf}, \emph{badal}, and \emph{taukid} (14 total symbols). \texttt{parse\_makna\_gandul()} segments every line into typed spans (\texttt{ARABIC\_MATN}, \texttt{RUMUZ}, \texttt{PEGON\_GLOSS}) prior to neural vocalization.

\subsection{Neuro-Symbolic Guarded Pipeline}

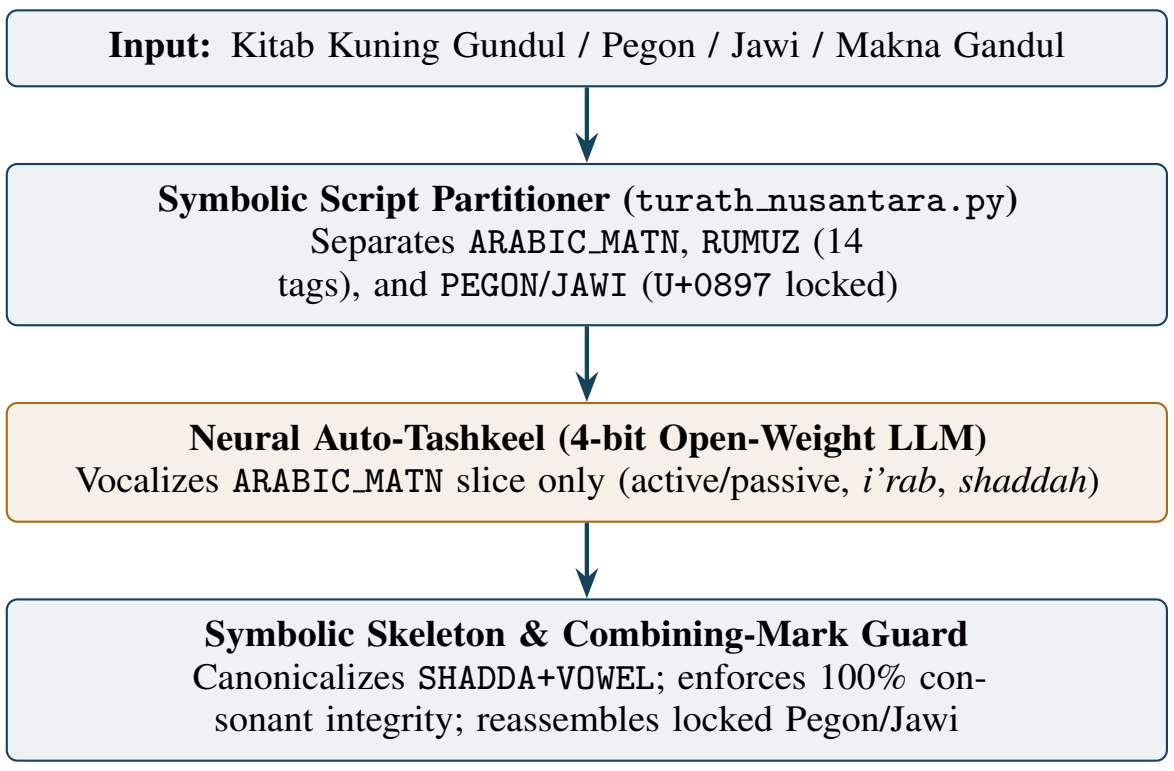
\begin{figure}[!htbp]
\centering
\begin{tikzpicture}[
  node distance=5mm,
  box/.style={rectangle, draw=primary, fill=primary!7, rounded corners=2pt, align=center, font=\scriptsize, inner sep=4pt, text width=0.88\linewidth},
  arr/.style={-{Stealth[length=2mm]}, thick, color=primary}
]
\node[box] (in) {\textbf{Input:} Kitab Kuning Gundul / Pegon / Jawi / Makna Gandul};
\node[box, below=of in] (part) {\textbf{Symbolic Script Partitioner (\texttt{turath\_nusantara.py})}\\Separates \texttt{ARABIC\_MATN}, \texttt{RUMUZ} (14 tags), and \texttt{PEGON}/\texttt{JAWI} (\texttt{U+0897} locked)};
\node[box, below=of part, draw=accent, fill=accent!10] (llm) {\textbf{Neural Auto-Tashkeel (4-bit Open-Weight LLM)}\\Vocalizes \texttt{ARABIC\_MATN} slice only (active/passive, \emph{i'rab}, \emph{shaddah})};
\node[box, below=of llm] (guard) {\textbf{Symbolic Skeleton \& Combining-Mark Guard}\\Canonicalizes \texttt{SHADDA+VOWEL}; enforces 100\% consonant integrity; reassembles locked Pegon/Jawi};
\draw[arr] (in) -- (part);
\draw[arr] (part) -- (llm);
\draw[arr] (llm) -- (guard);
\end{tikzpicture}
\caption{Neuro-Symbolic Guarded Pipeline for Turath-Nusantara.}
\label{fig:pipeline}
\end{figure}

Figure~\ref{fig:pipeline} illustrates the hybrid architecture evaluated in \texttt{eval\_turath\_nusantara\_neurosymbolic.py}. Deterministic tasks (Tracks 1--3) route directly to symbolic engines, while Track 4 (\emph{Auto-Tashkeel}) wraps the LLM with two symbolic guards: (i) a \textbf{Script Repertoire Partitioner} that locks Pegon/Jawi tokens and \texttt{U+0897} \emph{pepet} verbatim before sending only \texttt{ARABIC\_MATN} spans to the LLM, and (ii) a \textbf{Consonant-Skeleton \& Combining-Mark Guard} that canonicalizes \texttt{SHADDA+VOWEL} order and verifies 1-to-1 base consonant identity per word, guaranteeing 100.00\% consonant integrity.

\section{Benchmark Design (v0.2, $n=240$)}

Turath-Nusantara v0.2 expands v0.1 ($n=120$) to \textbf{240 clean-room items} (60 per track; SHA-256 \texttt{319a7b5c...}):
\begin{enumerate}
  \setlength{\itemsep}{2pt}\setlength{\parskip}{0pt}
  \item \textbf{\texttt{SCRIPT\_NORMALIZATION} (60 items):} 30 Pegon, 15 DBP Jawi, and 15 Classical Arabic normalization traps.
  \item \textbf{\texttt{PEGON\_JAWI\_TRANSLITERATION} (60 items):} 30 Pegon (Javanese/Indonesian/Islamic terms with \emph{pepet} and retroflexes) and 30 DBP Jawi Malay (including reduplication).
  \item \textbf{\texttt{MAKNA\_GANDUL\_PARSING} (60 items):} Interlinear pesantren clauses modeled on \emph{Al-Ajurrumiyyah} (20), \emph{Safinatun Najah} (15), \emph{Ta'lim al-Muta'allim} (15), and \emph{Arba'in Nawawiyyah} (10).
  \item \textbf{\texttt{KITAB\_KUNING\_AUTO\_TASHKEEL} (60 items):} 12 items per each of the 5 verified failure modes: active vs.\ passive homographs, \emph{i'rab} case endings (CE vs.\ no-CE), \emph{shaddah} gemination, classical \emph{iltiqa' as-sakinayn}, and Arabic--Pegon/Jawi code-switching.
\end{enumerate}

All 34 unit tests in \texttt{turath\_nusantara.py} and 240/240 oracle self-tests pass deterministically.

\section{Experimental Results and Neuro-Symbolic Ablation}

We evaluated two 8B--9B 4-bit open-weight models on Turath-Nusantara v0.2 ($n=240$, greedy decoding, \texttt{enable\_thinking=False}): \texttt{aisingapore/Qwen-SEA-LION-v5-9B} (4-bit NF4 on NVIDIA L4) and \texttt{mlx-community/Qwen3-8B-4bit} (4-bit MLX on Apple M4). Table~\ref{tab:results} compares Pure-LLM Zero-Shot against the Neuro-Symbolic Guarded pipeline, while Table~\ref{tab:ablation} isolates Track 4 (\emph{Auto-Tashkeel}, $n=60$) across all 5 failure modes.

\begin{table*}[!htbp]
\centering
\caption{Verified Turath-Nusantara v0.2 ($n=240$) Pure-LLM Zero-Shot vs.\ Neuro-Symbolic Guarded ablation across NVIDIA L4 (NF4) and Apple M4 (MLX 4-bit).}
\label{tab:results}
\small
\begin{tabularx}{\textwidth}{l l c c c c c c}
\toprule
\textbf{Model (Quant / Hardware)} & \textbf{Mode} & \textbf{Overall Exact} & \textbf{Cons. Int.} & \textbf{DER (CE)} & \textbf{DER (no-CE)} & \textbf{WER (CE)} & \textbf{WER (no-CE)} \\
\midrule
Symbolic Oracle & Deterministic & \textbf{100.00\%} (240/240) & 100.00\% & 0.0000 & 0.0000 & 0.0000 & 0.0000 \\
\midrule
\texttt{Qwen-SEA-LION-v5-9B} (NF4, L4) & Zero-Shot & 23.75\% (57/240) & 76.67\% & 0.2215 & 0.2170 & 0.4100 & 0.3372 \\
\texttt{Qwen-SEA-LION-v5-9B} (NF4, L4) & \textbf{Neuro-Symbolic} & \textbf{82.08\%} (197/240) & \textbf{100.00\%} & \textbf{0.1742} & \textbf{0.1623} & 0.4133 & \textbf{0.3192} \\
\midrule
\texttt{Qwen3-8B-4bit} (MLX, Apple M4) & Zero-Shot & 9.17\% (22/240) & 68.33\% & 0.3752 & 0.3705 & 0.6550 & 0.5736 \\
\texttt{Qwen3-8B-4bit} (MLX, Apple M4) & \textbf{Neuro-Symbolic} & \textbf{77.50\%} (186/240) & \textbf{100.00\%} & \textbf{0.3236} & \textbf{0.3100} & \textbf{0.6481} & \textbf{0.5625} \\
\bottomrule
\end{tabularx}
\end{table*}

\begin{table}[!htbp]
\centering
\caption{Track 4 (\emph{Auto-Tashkeel}, $n=60$) failure-mode ablation for \texttt{Qwen-SEA-LION-v5-9B} (Zero-Shot $\rightarrow$ Neuro-Symbolic).}
\label{tab:ablation}
\small
\begin{tabularx}{\linewidth}{X c c c}
\toprule
\textbf{Failure Mode ($n=12$ each)} & \textbf{Cons. Int.} & \textbf{DER (CE)} & \textbf{$\Delta$ DER} \\
\midrule
Active vs.\ Passive & 100.0\% $\rightarrow$ 100.0\% & 0.1226 $\rightarrow$ 0.1226 & 0.0\% \\
\emph{I'rab} Case Endings & 66.7\% $\rightarrow$ \textbf{100.0\%} & 0.2636 $\rightarrow$ \textbf{0.2020} & $-$23.4\% \\
\emph{Shaddah} Gemination & 83.3\% $\rightarrow$ \textbf{100.0\%} & 0.1839 $\rightarrow$ \textbf{0.1544} & $-$16.0\% \\
Classical \emph{Iltiqa'} & 75.0\% $\rightarrow$ \textbf{100.0\%} & 0.1149 $\rightarrow$ \textbf{0.1071} & $-$6.8\% \\
Code-Switch (AR+Pegon) & 58.3\% $\rightarrow$ \textbf{100.0\%} & 0.4222 $\rightarrow$ \textbf{0.2847} & \textbf{$-$32.6\%} \\
\bottomrule
\end{tabularx}
\end{table}

\takeaway{Key Ablation Findings}{Wrapping open-weight 4-bit LLMs with \texttt{turath\_nusantara.py} lifts v0.2 overall exact accuracy by +58.33 pp for \texttt{Qwen-SEA-LION-v5-9B} (23.75\% $\rightarrow$ 82.08\%) and +68.33 pp for \texttt{Qwen3-8B-4bit} (9.17\% $\rightarrow$ 77.50\%), eliminates 100\% of base consonant hallucinations (16 reverted Arabic words and 17 locked Nusantara tokens on SEA-LION), and reduces code-switched Auto-Tashkeel DER by 32.6\% relative.}

Three diagnostic insights stand out from the v0.2 evaluation:
\begin{enumerate}
  \setlength{\itemsep}{2pt}\setlength{\parskip}{0pt}
  \item \textbf{Regional Pretraining Still Matters Inside Track 4:} Even after symbolic routing solves Tracks 1--3 deterministically, \texttt{Qwen-SEA-LION-v5-9B} outperforms \texttt{Qwen3-8B-4bit} on guarded Kitab Kuning Auto-Tashkeel DER by nearly 2$\times$ (0.1742 vs.\ 0.3236) and WER without case endings by 24.3 points (0.3192 vs.\ 0.5625).
  \item \textbf{Pure-LLM Collapse on Code-Switching:} Zero-shot \texttt{Qwen-SEA-LION-v5-9B} achieves only 5.00\% (3/60) on \texttt{SCRIPT\_NORMALIZATION} and drops to 58.33\% consonant integrity (0.4222 DER) on Arabic--Pegon/Jawi code-switched lines. Pre-partitioning Pegon/Jawi tokens restores 100.00\% integrity and cuts DER to 0.2847 ($-$32.6\%).
  \item \textbf{Persistent \emph{I'rab} Case-Ending Gap:} Across both models, final \emph{i'rab} case endings add +7.3 to +9.4 percentage points of WER (0.3192 $\rightarrow$ 0.4133 on guarded SEA-LION; 0.5625 $\rightarrow$ 0.6481 on guarded Qwen3), highlighting syntactic case restoration as the primary frontier for future fine-tuning.
\end{enumerate}

\section{Conclusion}

Turath-Nusantara v0.2 provides the first unified, clean-room Apache-2.0 benchmark (240 items) and deterministic Unicode 16.0 toolkit bridging Classical Arabic \emph{Kitab Kuning Gundul}, \emph{Aksara Pegon}, DBP \emph{Aksara Jawi}, and Pesantren \emph{Makna Gandul}. Our cross-hardware evaluations on NVIDIA L4 and Apple M4 confirm that pure-LLM pipelines cannot reliably enforce Nusantara script invariants or preserve consonant skeletons during diacritization, whereas a lightweight Neuro-Symbolic Guard eliminates consonant hallucination and slashes diacritic error rates by up to 32.6\% on code-switched heritage texts.

\end{document}